\documentclass{article}
\usepackage{spconf,amsmath,amssymb,graphicx,booktabs,multirow,url}
\usepackage[hidelinks]{hyperref}
\usepackage{microtype,flushend}
\title{RESIDUAL-GUIDED DORA FOR BLUR-ROBUST IMAGE MANIPULATION LOCALIZATION}
\name{\href{https://orcid.org/0009-0007-2330-8680}{Wenkun Chen}$^{1}$, \href{https://orcid.org/0000-0002-0429-446X}{Kangshun Li}$^{2,3,\dagger}$, \href{https://orcid.org/0009-0008-3790-0076}{Ruilin He}$^{4}$, \href{https://orcid.org/0009-0001-4945-6733}{Kaihao Chen}$^{3}$, \href{https://orcid.org/0000-0002-6390-9890}{Guangdong Bai}$^{1}$, \href{https://orcid.org/0000-0003-4855-1912}{Chuan Yan}$^{1,*}$}
\address{
$^{1}$ Department of Computer Science, City University of Hong Kong\\
$^{2}$ College of Big Data and Computer Science, Guangdong Baiyun University\\
$^{3}$ College of Mathematics and Informatics, South China Agricultural University\\
$^{4}$ Institute of Artificial Intelligence, Xiamen University\\
wenkuchen2-c@my.cityu.edu.hk \quad $^{\dagger}$likangshun@sina.com\\
36920261153338@xmu.edu.cn \quad kaihaochen1@163.com\\
g.bai@cityu.edu.hk \quad $^{*}$c.yan@cityu.edu.hk\\
$^{*}$First corresponding author: Chuan Yan; $^{\dagger}$Second corresponding author: Kangshun Li}

\AddToHookNext{shipout/foreground}{%
  \put(0,-45){\makebox[\paperwidth][c]{\fontsize{9}{11}\selectfont
    \shortstack[c]{This work has been submitted to the IEEE for possible publication.\\[1pt]Copyright may be transferred without notice, after which this version may no longer be accessible.}}}%
}
\begin{document}
\ninept
\maketitle

\begin{abstract}
Gaussian blur suppresses the forensic traces used to localize manipulated
regions. We train DINOv3-IML across six blur levels, adapt the fused QKV
projections with DoRA, and inject gated residual features at four depths.
Only 6.61\% of the parameters are trainable. With CASIA2-only training,
CASIAv1 Pixel F1 at $23\times23$ blur rises from 0.5974 to 0.7752.
The five-dataset clean mean stays near the baseline (0.7998 versus
0.7976), despite a drop on Columbia. Under multi-source
training, CASIAv1 Blur-23 F1 rises from 0.4514 to 0.8137.
Broader blur training accounts for most of the gain. At rank 128 under this
schedule, adding the residual branch to LoRA raises five-dataset Blur-23 F1 by
0.0145 across three seeds. With independent checkpoint selection on
CASIA2, the full model outperforms branch-free LoRA on this metric
in all three runs (mean gain 0.0099).
\end{abstract}


\section{Introduction}
\label{sec:introduction}
Third-party plugins have enabled image editing in ChatGPT~\cite{yan2024exploring}.
Image manipulation localization~(IML) depends on weak forensic traces that distinguish edited pixels from untouched ones. Post-processing can remove these traces while leaving the image visually recognizable. Existing localizers therefore combine RGB features with noise-sensitive, boundary, or contextual cues \cite{mvss,trufor,transforensics}. Related work improves robustness to post-processing through explicit compression modeling \cite{catnet}, image restoration \cite{reloc}, and pixel-level contrastive learning \cite{mpc}.

DINOv3-IML \cite{dinov3iml} adapts a frozen DINOv3 encoder \cite{dinov3}
with LoRA \cite{lora} and reports a 17.0-point gain over the previous best
method under the CAT-Net protocol. CLUE also uses LoRA for forgery
localization \cite{clue}. Of the operations tested in DINOv3-IML, Gaussian
blur causes the largest drop. In our reproduction, CASIAv1 Pixel F1 falls
from 0.8825 to 0.5974 with CASIA2-only training and from 0.9060 to 0.4514
with CAT-style training at $23\times23$ blur (Fig.~\ref{fig:blurcurve}).
Both scores still exceed those of the available MVSS-Net and TruFor
checkpoints under the same evaluator (Table~\ref{tab:context}).

Blur augmentation improves robustness but can hurt clean accuracy.
It does not explicitly exploit residual forensic cues that survive smoothing.
We test how kernel range affects this trade-off and whether residuals
help at a fixed blur schedule.

\noindent\textbf{Our Work.}
We broaden the training kernel range, adapt the fused QKV projections
with DoRA \cite{dora}, and inject constrained residual features at four
encoder depths. Most of the gain under strong blur comes from the training
schedule. With the schedule and rank fixed, the residual branch improves
the five-dataset Blur-23 mean with either adapter. The difference between
LoRA and DoRA with the same branch is smaller and varies across seeds.

\noindent\textbf{Contributions.}
\begin{itemize}
    \item We vary blur probability and kernel range separately to measure their effects on localization under strong blur.
    \item We introduce gated residual injection at four encoder depths and compare LoRA and DoRA with and without this branch across three seeds.
    \item We test unseen Gaussian kernels and motion blur, and use a source-disjoint CASIA2 split to assess how checkpoint selection affects the results.
\end{itemize}
\noindent\textbf{Availability.}
The core implementation and CASIA2 configuration are available at {\urlstyle{same}\url{https://github.com/DiVincenzo11/BlurDoRA-IML}}. Full training and evaluation code, additional configurations, and checkpoints will be released upon publication.

\section{Residual-Guided Adaptation}
\label{sec:method}

Let $x\in\mathbb{R}^{3\times512\times512}$ denote an input image,
$y\in\{0,1\}^{512\times512}$ its manipulation mask, and
$p(x)\in[0,1]^{512\times512}$ the predicted probability map. We build on
DINOv3-IML \cite{dinov3iml} and initialize its encoder with Meta's DINOv3
ViT-L/16 checkpoint pretrained on LVD-1689M \cite{dinov3}. We retain the
DINOv3-IML localization-head architecture and modify three parts of the
baseline: the blur schedule, the QKV adaptation, and the residual pathway.

For a $512\times512$ input, the 24-block encoder produces a $32\times32$
grid of 1024-dimensional patch features. The localization head contains two
$3\times3$ Conv--BN--ReLU layers with 1024--512--256 channels, followed by a
$1\times1$ convolution. The resulting logits are bilinearly upsampled by 16
and passed through a sigmoid.

\begin{figure*}[t]
\centering
\includegraphics[width=0.90\textwidth]{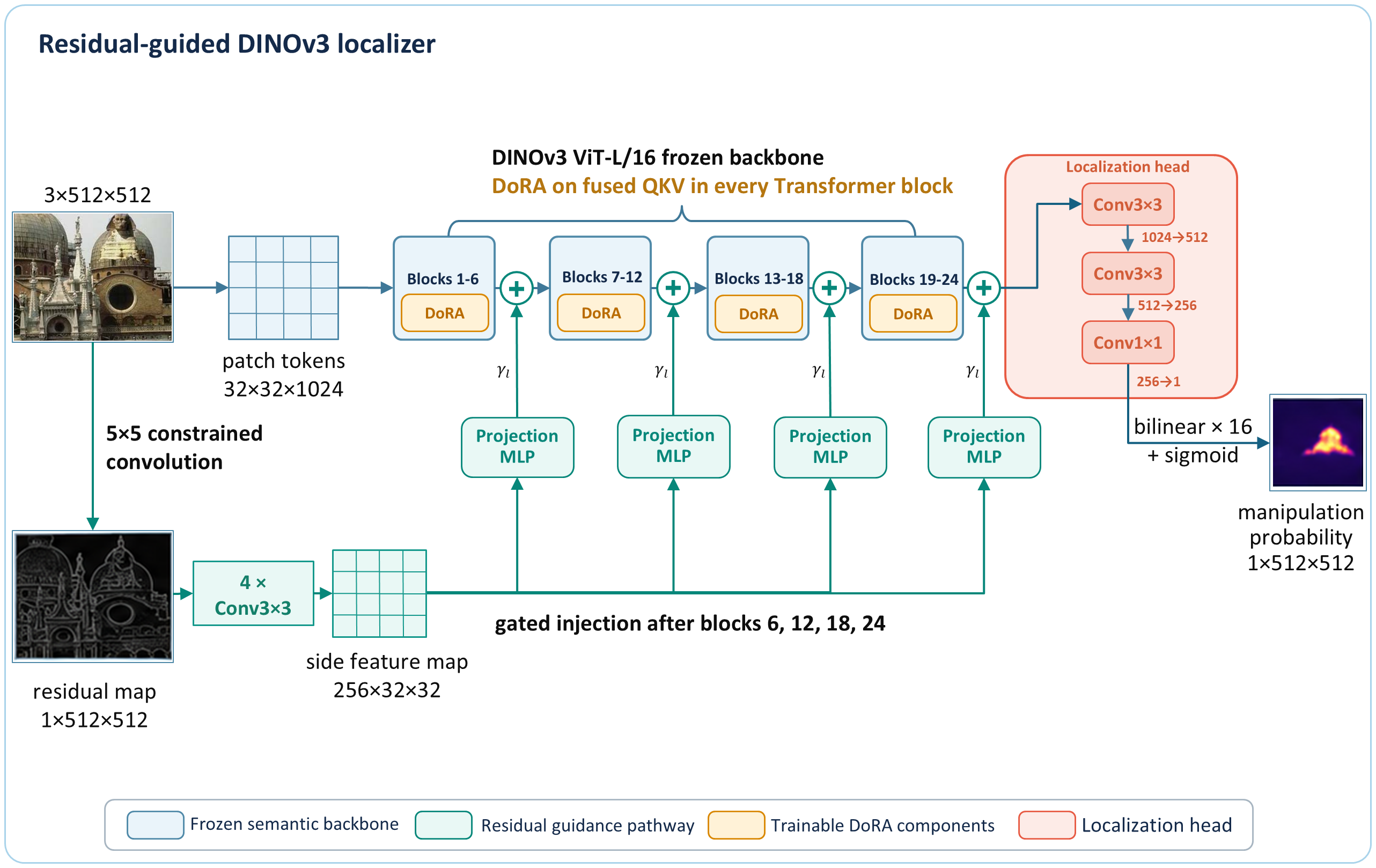}
\caption{Overview of the proposed adaptation. A constrained residual branch
injects projected side features after blocks 6, 12, 18, and 24 through
independently learned, zero-initialized gates. DoRA adapts the fused QKV
projection in every Transformer block, while the pretrained DINOv3 weights
remain frozen.}
\label{fig:architecture}
\end{figure*}

\subsection{Blur sampling}

For each training image, we sample $k$ uniformly from the six values
3, 7, 11, 15, 19, and 23, and apply one $k\times k$ Gaussian kernel to the
native-resolution RGB image before resizing. We follow the IMDL-BenCo
implementation \cite{imdlbenco}, in which OpenCV derives the standard
deviation from the kernel size. Only the RGB image is blurred; the mask is
resized directly. All other augmentations follow the DINOv3-IML baseline.

The original schedule applies blur with probability 0.2 and samples
$k\in\{3,5,7\}$. We vary the kernel set and blur probability separately
in Sec.~\ref{sec:ablation}.

\subsection{QKV adaptation}

We apply DoRA \cite{dora} to the fused QKV projection in every Transformer
block. For a frozen weight $W_0\in\mathbb{R}^{3d\times d}$,
\begin{equation}
W'=m\odot
\frac{W_0+(\alpha/r)BA}
{\left\|W_0+(\alpha/r)BA\right\|_{2,\mathrm{row}}},
\label{eq:dora}
\end{equation}
where $A\in\mathbb{R}^{r\times d}$ and
$B\in\mathbb{R}^{3d\times r}$ form the low-rank update, and
$m\in\mathbb{R}^{3d}$ scales the normalized rows. With $d=1024$ and
$\alpha/r=2$, we use $(r,\alpha)=(64,128)$ for the CASIA2-only LoRA
baseline and $(128,256)$ for the full model.

\subsection{Residual injection}

A Bayar-constrained $5\times5$ convolution maps RGB to one residual channel
\cite{bayar}. For each input-channel kernel, the center coefficient is fixed
to $-1$, and the remaining coefficients sum to one. Four stride-2
$3\times3$ Conv--BN--ReLU blocks increase the channel count through
32, 64, 128, and 256, producing a $256\times32\times32$ feature map.
We flatten this map into side tokens
$S\in\mathbb{R}^{1024\times256}$.

After blocks $l\in\{6,12,18,24\}$, an independent two-layer GELU projection
$P_l:256\!\rightarrow\!487\!\rightarrow\!1024$ maps the side tokens to the
encoder dimension. The hidden width of 487 keeps the four projection MLPs within a
2.5M-parameter budget (2.499M parameters in total). We inject the
projected residual into the patch tokens as
\begin{equation}
T'_l=T_l+\gamma_lP_l(S),
\label{eq:injection}
\end{equation}
where each scalar gate $\gamma_l$ is initialized to zero and learned
independently. The residual pathway therefore has no effect at initialization.
Only patch tokens are updated; the class and register tokens remain in the
main encoder stream.

We optimize the DoRA parameters, residual branch, projection MLPs, gates, and
localization head. The training objective is
\begin{equation}
\mathcal{L}
=\mathcal{L}_{\mathrm{BCE}}(z,y)
+20\,\mathcal{L}_{\mathrm{BCE}}(z,y;e_7),
\label{eq:objective}
\end{equation}
where $z$ denotes the logits and $e_7$ is the seven-pixel-wide boundary
weighting mask derived from $y$. The same objective is used for the baseline
and controlled comparisons. The final model contains 324.60M parameters, of
which 21.45M (6.61\%) are trainable.

\section{Experiments}
\label{sec:experiments}

\subsection{Training and evaluation}

We train on 5,123 tampered image--mask pairs from CASIA2 \cite{casia}
and evaluate on CASIAv1, Columbia, NIST16, Coverage, and IMD2020
\cite{casia,columbia,nistmfc,coverage,imd2020}. The CAT-style protocol uses
the balanced IMDL-BenCo sampler \cite{imdlbenco} to draw 12,880 samples per
epoch from CASIA2, FantasticReality, IMD2020, and four TampCOCO variants.
We exclude IMD2020 from the CAT-style mean since it enters training.
We reproduce DINOv3-IML with LoRA ranks 64 and 32 for CASIA2-only and
CAT-style training, respectively.

We use AdamW for 100 epochs (initial learning rate $3\times10^{-4}$,
weight decay 0.05) with five epochs of linear warm-up and cosine decay.
By default (seed 42), we evaluate every four epochs and keep the
checkpoint with the best clean mean after epoch 20. These are development
scores. Original runs use four RTX 4080 SUPER GPUs except the CAT-style
baseline (one). Both CAT-style runs accumulate gradients over 30 global
microbatches of 8 (effective batch size 240).

We average per-image IMDL-BenCo Pixel F1 at threshold 0.5 and weight
datasets equally. Clean denotes images without added blur. Blur-23
denotes $23\times23$ Gaussian blur before resizing, evaluated on the 920
CASIAv1 images unless a different set is specified. We resize RGB images
by linear interpolation and masks by nearest neighbor, and normalize RGB
with ImageNet statistics. On NIST16 we first cap the longer side at 1024.

\subsection{Ablation study}

\label{sec:ablation}
With LoRA-64, six-level training raises CASIAv1 Blur-23 F1 from 0.5974
to 0.7400 but lowers the clean mean from 0.7976 to 0.7711
(Table~\ref{tab:ablation}). To separate the two changes, we expand only
the kernel set, keeping the blur probability at 0.2. This gives 0.7102 at Blur-23.
Applying blur to every image with the original kernels gives 0.6570.
Expanding the kernel set thus gives the larger gain at this rank.

\begin{table}[t]
\centering
\caption{CASIA2-only training (seed 42). Clean averages five datasets.
B23 is CASIAv1 Blur-23 F1. Res.\ denotes the residual branch.}
\label{tab:ablation}
\setlength{\tabcolsep}{3.2pt}
\begin{tabular}{llcccc}
\toprule
Blur & Adapter & Rank & Res. & Clean & B23 \\
\midrule
Original & LoRA & 64  & No  & .7976 & .5974 \\
Original & LoRA & 128 & No  & .7873 & .5859 \\
Six-level & LoRA & 64 & No  & .7711 & .7400 \\
\midrule
Six-level & LoRA & 128 & No  & .7846 & .7631 \\
Six-level & DoRA & 128 & No  & .7801 & .7605 \\
Six-level & LoRA & 128 & Yes & .7950 & .7668 \\
Six-level & DoRA & 128 & Yes & \textbf{.7998} & \textbf{.7752} \\
\bottomrule
\end{tabular}
\end{table}

Raising the rank alone does not recover the clean loss. With residual
guidance, DoRA reaches 0.7998 on average, although clean F1 on Columbia
falls from 0.9368 to 0.9069 relative to the original LoRA-64 baseline.

\subsection{Residual guidance across seeds}
\label{sec:seeds}

We compare both adapters at rank 128 under six-level blur training
(Table~\ref{tab:seeds}). At seed 42 we reuse the branch-free LoRA and
full-model checkpoints from Table~\ref{tab:ablation} and retrain the
other two configurations.

\begin{table}[t]
\centering
\caption{Rank-128 ablation with six-level blur training. Each entry is
the mean $\pm$ sample SD across seeds 42--44. For each seed, we
average Pixel F1 over the five datasets.}
\label{tab:seeds}
\setlength{\tabcolsep}{4pt}
\begin{tabular}{lccc}
\toprule
Adapter & Res. & Clean & Blur-23 \\
\midrule
\multicolumn{4}{l}{Selection on the five clean datasets} \\
LoRA & No & $.7785\pm.0053$ & $.6593\pm.0157$ \\
DoRA & No & $.7817\pm.0053$ & $.6607\pm.0119$ \\
LoRA & Yes & $.7886\pm.0111$ & $.6738\pm.0163$ \\
DoRA & Yes & $.7881\pm.0103$ & $.6759\pm.0093$ \\
\midrule
\multicolumn{4}{l}{Selection on the CASIA2 holdout} \\
LoRA & No & $.7726\pm.0098$ & $.6448\pm.0124$ \\
DoRA & Yes & $.7776\pm.0163$ & $.6548\pm.0200$ \\
\bottomrule
\end{tabular}
\end{table}

With LoRA, adding the branch raises the clean and Blur-23 means by
0.0101 and 0.0145, respectively. With DoRA, the Blur-23 gain is 0.0152.
Switching from LoRA to DoRA with the same branch adds 0.0021 at
Blur-23 on average, with a gain in only one run.
Relative to LoRA without the branch, the full model gains
$0.0096\pm0.0051$ on clean images and $0.0166\pm0.0070$ at Blur-23
(paired differences across seeds).

Removing the gates lowers five-dataset Blur-23 F1 by 0.0200 at seed 42.
Training the $5\times5$ filter freely after Bayar initialization yields
0.6792 across seeds, close to 0.6759 with the constraint.

With the same six kernels but a blur probability of 0.2, branch-free
LoRA-128 scores higher on clean images (0.7960 versus 0.7881) but
trails the full model at Blur-23 in all three runs (0.6628 versus 0.6759).

To keep the five benchmarks out of checkpoint selection, we group CASIA2
images that share a host or donor and reserve 512 images (10\%) for
validation. We train the full model and LoRA-128 without the branch on
the remaining 4,611 images and select on clean validation F1 alone.
All seeds use the same split. The full model improves five-dataset
Blur-23 F1 in all three runs and clean F1 in two. The paired gains
are $0.0099\pm0.0111$ and $0.0050\pm0.0078$, respectively, computed
before rounding. At Blur-23, mean F1 rises by 0.0415 on Columbia but
falls by 0.0063 on CASIAv1 and 0.0145 on Coverage.

\begin{figure*}[!t]
\centering
\includegraphics[width=0.85\textwidth]{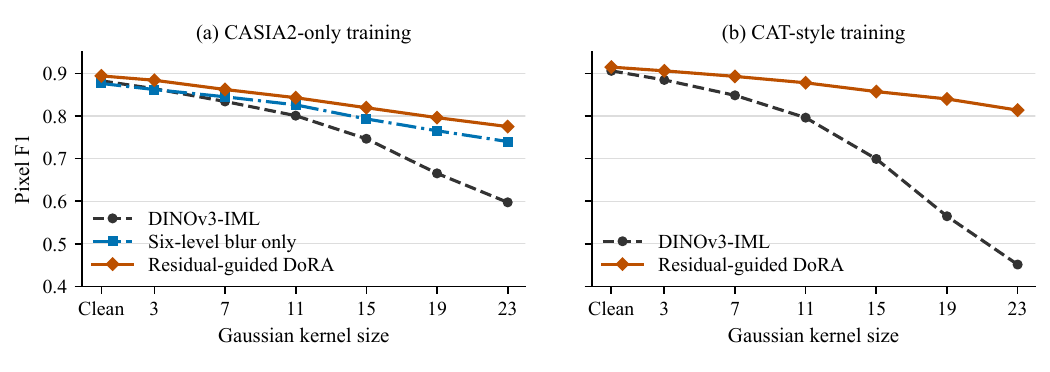}
\caption{CASIAv1 Pixel F1 under (a) CASIA2-only and (b) CAT-style
training. Each curve uses one fixed checkpoint across blur levels. Panel (a)
also shows LoRA-64 trained with the six-level schedule.}
\label{fig:blurcurve}
\includegraphics[width=0.80\textwidth]{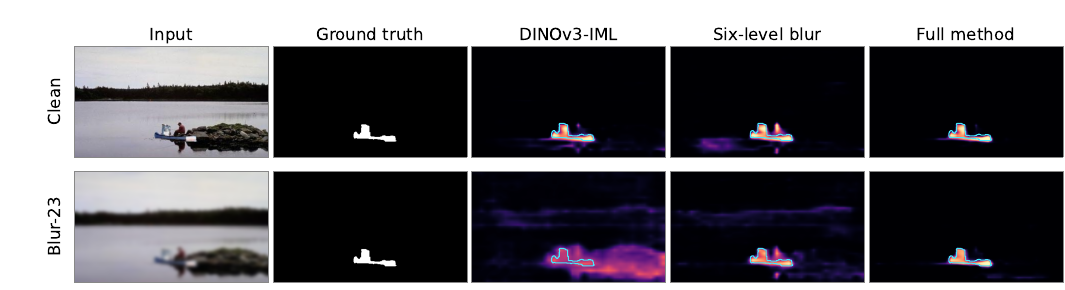}
\caption{CASIAv1 clean (top) and Blur-23 (bottom) localization under CASIA2-only
training. Columns: input, mask, DINOv3-IML, six-level blur LoRA-64, and the
full model. Maps share a $[0,1]$ scale; cyan contours mark the mask boundary.}
\label{fig:qualitative}
\end{figure*}

\subsection{Robustness under two training protocols}

Six-level training drives most of the gain at large kernels
(Fig.~\ref{fig:blurcurve}(a)). The full model also recovers accuracy under
mild blur and reduces background responses at Blur-23 (Fig.~\ref{fig:qualitative}).
With CAT-style training (Table~\ref{tab:context}, Fig.~\ref{fig:blurcurve}(b)),
the clean mean rises from 0.8285 to 0.8354 and CASIAv1 Blur-23 F1
from 0.4514 to 0.8137. This system-level comparison cannot isolate
individual component effects.

\begin{table}[t]
\centering
\caption{Pixel F1 under a common evaluator. We retest public checkpoints
trained on other data for reference only. Clean covers five datasets for
public models and four for CAT-style runs. Blur-23 uses CASIAv1.}
\label{tab:context}
\setlength{\tabcolsep}{5pt}
\begin{tabular}{lcc}
\toprule
Model / checkpoint & Clean avg. & Blur-23 \\
\midrule
\multicolumn{3}{l}{Public checkpoints (different training data)} \\
MVSS-Net \cite{mvss} & .4802 & .0090 \\
TruFor \cite{trufor} & .6232 & .1642 \\
\midrule
\multicolumn{3}{l}{CAT-style training (our runs)} \\
DINOv3-IML, LoRA-32 & .8285 & .4514 \\
Residual-guided DoRA & \textbf{.8354} & \textbf{.8137} \\
\bottomrule
\end{tabular}
\end{table}

\subsection{Generalization and limitations}

On CASIAv1 we test Gaussian kernels outside the six-level schedule and
motion blur. We keep the CASIA2-only checkpoints fixed (seed 42).
Table~\ref{tab:transfer} reports paired 95\% confidence intervals
from 10,000 bootstrap resamples of the 920 images (seed 42).
These intervals reflect image variability for fixed checkpoints.

\begin{table}[t]
\centering
\caption{CASIAv1 Pixel F1 gain of the full model over the original
LoRA-64 baseline. Gaussian kernels have size $k\times k$. Motion
blur uses length $l$ in pixels and angle $\theta$.}
\label{tab:transfer}
\setlength{\tabcolsep}{2.3pt}
\begin{tabular}{@{}ccc@{\hspace{8pt}}ccc@{}}
\toprule
\multicolumn{3}{c}{Gaussian} & \multicolumn{3}{c}{Motion} \\
\cmidrule(r){1-3}\cmidrule(l){4-6}
$k$ & Gain & 95\% CI & $l/\theta$ & Gain & 95\% CI \\
\midrule
5 & $.0285$ & $[.0179,.0395]$ & $7/0^\circ$ & $.0516$ & $[.0389,.0645]$ \\
9 & $.0320$ & $[.0195,.0444]$ & $7/45^\circ$ & $.0932$ & $[.0761,.1098]$ \\
13 & $.0497$ & $[.0362,.0634]$ & $7/90^\circ$ & $.0503$ & $[.0377,.0629]$ \\
17 & $.1053$ & $[.0879,.1223]$ & $15/0^\circ$ & $.0953$ & $[.0795,.1116]$ \\
21 & $.1559$ & $[.1373,.1755]$ & $15/45^\circ$ & $.0986$ & $[.0784,.1188]$ \\
25 & $.2017$ & $[.1797,.2236]$ & $15/90^\circ$ & $.1141$ & $[.0953,.1328]$ \\
27 & $.2263$ & $[.2043,.2483]$ & $23/0^\circ$ & $.1062$ & $[.0873,.1248]$ \\
31 & $.2540$ & $[.2311,.2768]$ & $23/45^\circ$ & $.0143$ & $[-.0053,.0343]$ \\
 & &  & $23/90^\circ$ & $.0969$ & $[.0772,.1160]$ \\
\bottomrule
\end{tabular}
\end{table}

All eight Gaussian intervals lie above zero. The gain reaches 0.2540
at $k=31$, beyond the largest training kernel ($k=23$). Eight of
nine motion intervals lie above zero. At 23 pixels and $45^\circ$,
the interval includes zero.

We exclude CocoGlide \cite{trufor} from training and checkpoint
selection. On its 512 manipulated images, clean F1 falls from 0.6369
to 0.5598 and Blur-23 F1 rises from 0.1060 to 0.1658 relative to LoRA-64.
With CASIA2 holdout selection, the full model trails branch-free LoRA-128
at Blur-23 in all three runs (mean gap 0.0133). The five-dataset gain
does not extend to every manipulation source.

\subsection{Inference cost}

On one RTX 4080 SUPER, batch-1 $512\times512$ inference without mixed
precision takes 42.0 ms for DINOv3-IML and 55.3 ms for the full model
(200 runs after 50 warm-ups). Peak GPU allocation rises from 1260 to
1347 MiB. Only 6.61\% of parameters are trainable, but inference still
requires the full frozen backbone.

\section{Conclusion}

Broader blur training drives most of the CASIAv1 gain. Against LoRA-64,
95\% CIs lie above zero for 8/8 unseen Gaussian kernels
and 8/9 motion settings. At rank 128, residuals raise five-dataset Blur-23
F1 for both adapters. With CASIA2-only selection, the full model exceeds
branch-free LoRA-128 on this metric in all three runs. Mean clean F1 stays
near LoRA-64 but falls on Columbia and CocoGlide. Future work should
improve transfer across manipulation sources.

\section{Acknowledgment}
This work was supported by the National Natural Science Foundation of China under Grant 62366003.

\section{Compliance with Ethical Standards}
The authors declare no conflicts of interest. We use existing image-forensics
benchmark datasets and conduct no experiments involving people or animals.
Ethical approval was not required.

\clearpage
\spaceskip=\fontdimen2\font plus \fontdimen3\font minus 1pt

\end{document}